\documentclass[lettersize,journal]{IEEEtran}
\usepackage{amsmath,amsfonts}
\usepackage{algorithmic}
\usepackage{algorithm}
\usepackage{array}
\usepackage[caption=false,font=normalsize,labelfont=sf,textfont=sf]{subfig}
\usepackage{textcomp}
\usepackage{stfloats}
\usepackage{url}
\usepackage{verbatim}
\usepackage{graphicx}
\usepackage{cite}
\graphicspath{{figures/}}
\usepackage[T1]{fontenc}
\usepackage{amssymb}
\usepackage[table]{xcolor}
\usepackage{booktabs}
\usepackage{multirow}
\usepackage{tabularx}
\usepackage{makecell}
\usepackage{pifont}
\usepackage{tikz}
\usepackage{hyperref}

\DeclareRobustCommand{\fullc}{\tikz[baseline=-0.6ex]\fill (0,0) circle (2.3pt);}
\DeclareRobustCommand{\halfc}{\tikz[baseline=-0.6ex]{\draw (0,0) circle (2.3pt); \fill (0,-2.3pt) arc (-90:90:2.3pt) -- cycle;}}
\DeclareRobustCommand{\noc}{\tikz[baseline=-0.6ex]\draw (0,0) circle (2.3pt);}
\newcommand{\cmark}{\ding{51}}
\newcommand{\xmark}{\ding{55}}
\newcommand{\tri}{$\triangle$}
\newcolumntype{Y}{>{\raggedright\arraybackslash}X}
\newcolumntype{P}[1]{>{\raggedright\arraybackslash}p{#1}}
\newcolumntype{C}{>{\centering\arraybackslash}p{0.47cm}}
\definecolor{tA}{HTML}{DCEBF5}\definecolor{tB}{HTML}{FDEBC8}
\definecolor{tC}{HTML}{D8F0E7}\definecolor{tD}{HTML}{F5E0EC}
\definecolor{hdr}{HTML}{EDEDED}

\begin{document}

\title{Agentic IoT Benchmarking Through End-to-End Evaluation of Small-Large Model Collaboration}

\author{Muzammil Behzad,~\IEEEmembership{Senior Member,~IEEE}
\thanks{Muzammil Behzad is with King Fahd University of Petroleum \& Minerals, Saudi Arabia, and the SDAIA-KFUPM Joint Research Center for Artificial Intelligence. Email: muzammil.behzad@kfupm.edu.sa}
\thanks{This work was supported by King Fahd University of Petroleum \& Minerals (KFUPM) under grant numbers EC241013, IN26117, INAI2605 and CAI02704. The authors would also like to acknowledge the Saudi Data and AI Authority (SDAIA) and KFUPM through the SDAIA-KFUPM Joint Research Center for Artificial Intelligence for providing computational resources.}}



\maketitle

\begin{abstract}
AI agents on Internet of Things (IoT) devices increasingly pair an always-on small language model (SLM) with on-demand large language models (LLMs) at the edge or in the cloud. Evaluating these agents requires more than model accuracy because their practical value depends on task success, end-to-end latency, device energy, transmitted bytes, monetary cost, resilience to intermittent connectivity, and the privacy and security of data sent upstream. To unify these perspectives, this paper reviews the research on agent benchmarks, efficiency benchmarks, LLM routing, and IoT and edge simulation to examine end-to-end evaluation of small-large model collaboration. We formalize the collaborative agent as a routed, multi-tier decision process and define metrics that decompose latency, energy, communication, and cost across the device, network, edge, and cloud. We also present a taxonomy with four dimensions and ten metric families, covering effectiveness, efficiency, collaboration and resilience, and trustworthiness and statistical validity. The taxonomy includes formal definitions for more than twenty metrics. Our comparison of nineteen benchmarks and frameworks finds broad coverage of task success and tool use, but limited evaluation of network conditions, disconnection, collaboration, privacy, and security. The presented analytical models illustrate eight effects that single-number leaderboards can obscure, including how network round-trip time affects speculative decoding, when offloading reduces energy use, how errors compound across agent steps, and how small benchmarks limit statistical resolution. Finally, we describe a reference evaluation harness and reporting card, and identify directions for standardized, trace-driven, and trustworthy evaluation of collaborative agents in real-world IoT environments.
\end{abstract}

\begin{IEEEkeywords}
Artificial Intelligence, Internet of Things, AI Agents, Benchmarking, Edge Intelligence, Evaluation Metrics, Large Language Models, Small Language Models, Trustworthy AI
\end{IEEEkeywords}

\section{Introduction}
\IEEEPARstart{I}{nternet} of Things (IoT) is evolving from connected sensing toward connected intelligence~\cite{atzori2010iot}. While earlier deployments streamed measurements to a cloud back end for offline analytics, emerging systems are expected to interpret multimodal sensor data, plan multi-step actions, call tools, and interact with people in natural language, which are the defining capabilities of language-model-based agents~\cite{xi2025rise}. Large language models (LLMs) supply the knowledge and reasoning these capabilities require~\cite{openai2023gpt4}, but their size places them in data centers, whereas IoT devices are constrained by latency, energy, memory, and connectivity limits~\cite{mao2017mec}. Edge intelligence research has long recognized this gap between capability and deployability~\cite{letaief2022edgeai6g}, and it is now acute for agentic workloads, in which a single user goal may require many sequential model calls, each one adding delay, energy, and an opportunity for error.

To address the aforementioned challenges, small-large model collaboration has emerged as a pragmatic response. Small language models (SLMs) with roughly one to four billion parameters now run on phones and embedded boards after quantization~\cite{liu2024mobilellm}, and recent work argues that they are sufficient for most repetitive agentic sub-tasks~\cite{erdogan2024tinyagent}. Large models are then invoked only when needed, through query routing and cascades~\cite{ong2025routellm}, speculative or token-level collaboration~\cite{miao2024specinfer}, model partitioning across the device-edge-cloud continuum~\cite{zhang2025edgeshard}, or knowledge transfer from large to small models~\cite{gu2024minillm} as surveyed in recent work~\cite{li2025edgeslmsurvey}.

\subsection{Challenges in End-to-End Evaluation}
In collaborative IoT systems, interactions between on-device small language models (SLMs) and remote large language models (LLMs) affect task success, latency, energy use, communication cost, and privacy risks. The local handling of routine queries can reduce cost, but satellite handovers, slow uplinks, and sensitive data transfers may compromise deadlines, battery life, and privacy. Model-level leaderboards typically report only static-dataset accuracy~\cite{chang2024evalsurvey}. The agent benchmarks improve task realism but often assume continuous cloud access and omit cost and latency~\cite{liu2024agentbench,kapoor2025agentsmatter}. On the other hand, the systems benchmarks measure latency and energy but focus on single-model inference~\cite{laskaridis2024melt}, while network and IoT simulators model devices and links without evaluating output quality~\cite{kassing2020hypatia}. Consequently, the key deployment metrics remain fragmented and are rarely assessed together.

\subsection{Positioning and Contributions}
Table~\ref{tab:positioning} contrasts this paper with related work on LLM and agent evaluation, edge intelligence, edge LLMs, and small and large model collaboration. The prior papers focus on capabilities, applications, system trade-offs, or collaboration algorithms, while giving limited attention to energy, communication, and intermittent connectivity in end-to-end IoT evaluation~\cite{mohammadi2025agentevalsurvey,qu2025mobileedgellm,wang2025slmllmsurvey}. Building on work on cost-controlled agent evaluation, we extend this perspective to multi-tier IoT settings~\cite{kapoor2025agentsmatter}. To our knowledge, this is the first paper to make end-to-end evaluation of collaborative agents using small and large models its primary focus. This study therefore makes the following contributions:
\begin{enumerate}
\item We formalize the collaborative IoT agent as a routed multi-tier decision process and derive a decomposable end-to-end metric vector covering quality, latency, energy, communication, cost, resilience, and security.
\item We propose a four-dimension, ten-family taxonomy of evaluation metrics with formal definitions, units, and measurement points.
\item We systematically compare nineteen agent, efficiency, routing, and IoT benchmarks and frameworks and quantify their coverage gaps.
\item We derive eight analytical insights that show why single-number evaluation misleads in collaborative settings.
\item We describe a reference evaluation harness, protocol, and reporting card, and a prioritized research agenda.
\end{enumerate}

\begin{table*}[!t]
\centering
\caption{Positioning of this paper against representative studies and position papers on LLM and agent evaluation, edge intelligence, and SLM-LLM collaboration. \fullc\ comprehensive, \halfc\ partial, \noc\ absent.}
\label{tab:positioning}
\footnotesize
\setlength{\tabcolsep}{2.25pt}
\renewcommand{\arraystretch}{1.12}
\begin{tabular}{@{}l l c c c c c c c c c c c c@{}}
\toprule
\rowcolor{hdr} & & \multicolumn{3}{c}{\textbf{Scope}} & \multicolumn{5}{c}{\textbf{End-to-end metric coverage}} & \multicolumn{2}{c}{\textbf{Trust \& rigor}} & \multicolumn{2}{c}{\textbf{Framework}}\\
\cmidrule(lr){3-5}\cmidrule(lr){6-10}\cmidrule(lr){11-12}\cmidrule(l){13-14}
\rowcolor{hdr} \textbf{Work} & \textbf{Venue} & Agentic & SLM-LLM & IoT/edge & Quality & Latency & Energy & Comm. & Cost & Sec./priv. & Statistics & NTN/DTN & Harness \\
\midrule
Chang \textit{et al.}~\cite{chang2024evalsurvey} & ACM TIST'24 & \halfc & \noc & \noc & \fullc & \noc & \noc & \noc & \noc & \halfc & \halfc & \noc & \noc\\
Yehudai \textit{et al.}~\cite{yehudai2025agentevalsurvey} & arXiv'25 & \fullc & \noc & \noc & \fullc & \halfc & \noc & \noc & \halfc & \halfc & \halfc & \noc & \halfc\\
Mohammadi \textit{et al.}~\cite{mohammadi2025agentevalsurvey} & KDD'25 & \fullc & \noc & \noc & \fullc & \halfc & \noc & \noc & \halfc & \fullc & \halfc & \noc & \halfc\\
Kapoor \textit{et al.}~\cite{kapoor2025agentsmatter} & TMLR'25 & \fullc & \noc & \noc & \fullc & \halfc & \noc & \noc & \fullc & \noc & \fullc & \noc & \halfc\\
Zhou \textit{et al.}~\cite{zhou2019edgeintel} & Proc. IEEE'19 & \noc & \noc & \fullc & \halfc & \fullc & \fullc & \fullc & \noc & \halfc & \noc & \noc & \noc\\
Qu \textit{et al.}~\cite{qu2025mobileedgellm} & IEEE COMST'25 & \halfc & \halfc & \fullc & \halfc & \fullc & \fullc & \fullc & \halfc & \halfc & \noc & \noc & \noc\\
Li \textit{et al.}~\cite{li2025edgeslmsurvey} & arXiv'25 & \halfc & \fullc & \fullc & \halfc & \halfc & \halfc & \halfc & \halfc & \halfc & \noc & \noc & \noc\\
Wang \textit{et al.}~\cite{wang2025slmllmsurvey} & arXiv'25 & \halfc & \fullc & \halfc & \halfc & \halfc & \noc & \noc & \halfc & \fullc & \noc & \noc & \noc\\
Chen \textit{et al.}~\cite{chen2025collabmech} & arXiv'25 & \halfc & \fullc & \halfc & \halfc & \halfc & \halfc & \noc & \halfc & \halfc & \noc & \noc & \noc\\
\midrule
\textbf{This Paper (ours)} & - & \fullc & \fullc & \fullc & \fullc & \fullc & \fullc & \fullc & \fullc & \fullc & \fullc & \fullc & \fullc\\
\bottomrule
\end{tabular}
\end{table*}

\section{Paper Methodology and Terminology}
\label{sec:method}
\begin{figure}[!b]
\centering
\includegraphics[width=\columnwidth]{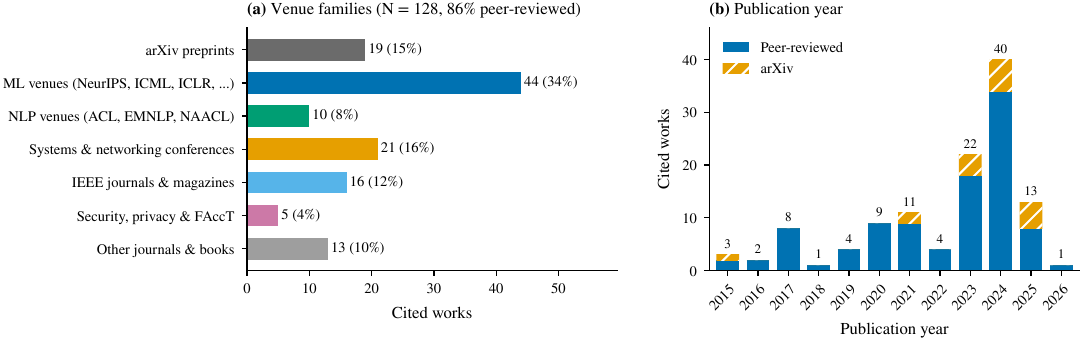}
\caption{Bibliography of this study. (a) Cited works by venue family. (b) Cited works by publication year, separating peer-reviewed venues from arXiv preprints. The concentration after 2023 reflects the recent emergence of agentic and collaborative evaluation.}
\label{fig:method}
\end{figure}

We searched IEEE Xplore, the ACM Digital Library, the ACL Anthology, OpenReview, and arXiv using combinations of the keywords {agent benchmark}, {LLM evaluation}, {model routing}, {cascade}, {speculative decoding}, {edge LLM}, {on-device language model}, {edge-cloud collaborative inference}, {energy measurement}, {IoT simulator}, and {non-terrestrial network}. We complemented keyword search with forward and backward citation chasing from seminal works~\cite{ong2025routellm}. We retained a work if it (i) defines or applies an evaluation metric, benchmark, or measurement methodology relevant to at least one tier of a collaborative agent, or (ii) introduces a collaboration mechanism whose evaluation exposes a metric requirement. 
Fig.~\ref{fig:method} summarizes the literature, which consists primarily of peer-reviewed publications. We also include arXiv preprints when they introduce widely used benchmarks or report recent results.

\subsection{Terminology}
We use {SLM} for a language model that fits the memory and energy envelope of the target device, typically below about four billion parameters after quantization~\cite{lu2024slm}, and {LLM} for a model served from edge servers or the cloud. {Collaboration} denotes any mechanism by which the two jointly produce an agent's actions, including routing, cascading, speculative decoding, partitioning, and distillation. An {episode} is one attempt by the agent to accomplish one task, consisting of a sequence of {steps}, each of which is an observation, a model decision, and possibly a tool call or an escalation. {End-to-end} evaluation measures outcomes at the episode level, from the arrival of the triggering event to the completion or abandonment of the task, while accounting for every tier the episode touches. We distinguish {outcome-level} metrics, which judge the final state, from {process-level} metrics, which judge the trajectory~\cite{ma2024agentboard}.

\section{System Model and Problem Formulation}
\label{sec:model}
\subsection{Collaborative Agent Model}
\begin{figure*}[!b]
\centering
\includegraphics[width=\textwidth]{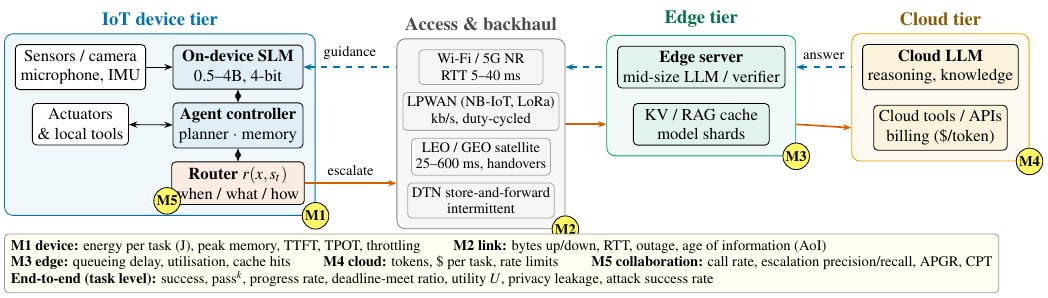}
\caption{System model of small-large model collaboration for agentic IoT. An on-device SLM agent perceives sensor streams and acts through local tools, a router decides \emph{when} to escalate to an edge or cloud LLM, \emph{what} to transmit, and \emph{how} to integrate the returned guidance. Escalations traverse heterogeneous access links, from 5G to LPWAN, satellite, and delay-tolerant store-and-forward. Measurement points M1-M5 mark where an end-to-end evaluation must instrument the system, the task-level metrics combine all of them.}
\label{fig:system}
\end{figure*}

Fig.~\ref{fig:system} illustrates the collaborative agent studied in this paper in which an on-device SLM perceives sensor streams and acts through local tools, while a router decides when to escalate to an edge or cloud LLM over heterogeneous access links, from 5G and LPWAN to satellite and delay-tolerant connections. The figure also marks the measurement points (M1-M5) at which an end-to-end evaluation must instrument the device, link, edge, cloud, and routing decisions, which the formal model below makes precise. Consider a task $\tau$ drawn from a task distribution $\mathcal{T}$. At step~$t$, the agent has state $s_t$, comprising its observation history, memory, and sensor context, and must emit an action $a_t$. The device hosts an SLM policy $\pi_S$, while the edge or cloud tiers host an LLM policy $\pi_L$. A router $r$ maps the state to a collaboration decision $z_t=r(s_t)\in\{0,1\}$, together with an encoding $\phi(s_t)$ of what is transmitted, such that
\begin{equation}
a_t = (1-z_t)\,\pi_S(s_t) + z_t\,g\!\left(\pi_S(s_t),\,\pi_L(\phi(s_t))\right),
\label{eq:policy}
\end{equation}
where $g$ integrates the large model's output into the local action, for example by replacing it, verifying it, or using it as guidance. Equation~\eqref{eq:policy} covers the main collaboration paradigms of Table~\ref{tab:paradigms}, which are routing and cascades set $z_t$ per query~\cite{ong2025routellm}, speculative decoding sets $z_t=1$ at token-block granularity with $g$ as verification~\cite{chen2023specsampling}, partitioning makes $\phi$ an intermediate activation~\cite{zhang2025edgeshard}, and agentic orchestration makes $\phi$ a sub-task description~\cite{kim2024llmcompiler}.

\begin{table*}[!t]
\centering
\caption{Collaboration paradigms between on-device SLMs and edge/cloud LLMs, what crosses the network, their dominant cost, characteristic failure modes, and the metrics an end-to-end evaluation must therefore report.}
\label{tab:paradigms}
\footnotesize
\renewcommand{\arraystretch}{1.15}
\begin{tabularx}{\textwidth}{@{}P{2.25cm} P{2.0cm} P{2.3cm} P{2.4cm} Y P{2.85cm}@{}}
\toprule
\rowcolor{hdr}\textbf{Paradigm} & \textbf{Decision granularity} & \textbf{What crosses the link ($\phi$)} & \textbf{Dominant cost} & \textbf{Characteristic failure modes} & \textbf{Metrics that must be reported}\\
\midrule
\rowcolor{tA} Routing / cascade~\cite{chen2024frugalgpt,ding2024hybridllm,ong2025routellm,aggarwal2024automix} & Query or step & Prompt and selected context & LLM tokens, RTT per call & Mis-routing of hard queries, router miscalibration under shift & Call rate, APGR, CPT, escalation precision/recall, \$/task\\
Speculative / token-level~\cite{leviathan2023speculative,chen2023specsampling,miao2024specinfer,hao2024hybridslm} & Token block & Draft tokens, verification results & One RTT per verification round & Speedup erased by RTT, low acceptance on domain shift & Acceptance rate $\alpha$, RTT-conditioned speedup, TPOT\\
\rowcolor{tA} Partitioning / split~\cite{kang2017neurosurgeon,teerapittayanon2017ddnn,li2020edgent,matsubara2022split,zhang2025edgeshard} & Layer or shard & Intermediate activations & Activation bytes, pipeline stalls & Bandwidth collapse, activation leakage & Bytes/task, E2E latency, throughput, leakage\\
Knowledge transfer~\cite{hinton2015distilling,gu2024minillm,hsieh2023distilling} & Offline or periodic & Training signal or adapters & Training energy, update bytes & Capability gap on tail tasks, staleness & Post-transfer accuracy, update cost, AoI of model\\
\rowcolor{tA} Agentic orchestration~\cite{shen2023hugginggpt,kim2024llmcompiler,erdogan2024tinyagent,wu2023autogen} & Sub-task & Plans, tool calls, summaries & Multiple LLM rounds & Error compounding, plan-execution mismatch & Success, pass$^k$, progress rate, steps/episode\\
Retrieval / memory offload~\cite{lewis2020rag,packer2023memgpt} & Context & Queries, retrieved passages & Retrieval latency & Stale or leaked memory & Context freshness (AoI), leakage ratio\\
\bottomrule
\end{tabularx}
\end{table*}

\subsection{End-to-End Cost Decomposition}
For an episode of $n$ steps, the end-to-end latency decomposes over device, link, and remote tiers as
\begin{equation}
T_{\mathrm{e2e}} = T_{\mathrm{sense}} + \sum_{t=1}^{n}\Big[T^{\mathrm{dev}}_t + T^{\mathrm{tool}}_t + z_t\,T^{\mathrm{off}}_t\Big],
\label{eq:latency}
\end{equation}
\begin{equation}
T^{\mathrm{off}}_t = \underbrace{\frac{b^{\uparrow}_t}{R^{\uparrow}(t)} + \tfrac{1}{2}\mathrm{RTT}(t)}_{T^{\uparrow}_t} + T^{q}_t + T^{\mathrm{rem}}_t + T^{\downarrow}_t,
\label{eq:offload}
\end{equation}
where the uplink delay $T^{\uparrow}_t$ depends on the payload $b^{\uparrow}_t$ and on the time-varying uplink rate $R^{\uparrow}(t)$, $T^{q}_t$ is the queueing delay at the remote server, and $T^{\mathrm{rem}}_t$ is the remote time to first token (TTFT) plus decoding time (time per output token, TPOT, times the output length). The device energy of the episode is
\begin{equation}
E_{\mathrm{dev}} = \sum_{t=1}^{n}\Big[P_{c}\,T^{\mathrm{dev}}_t + z_t\Big(P_{\mathrm{tx}}\frac{b^{\uparrow}_t}{R^{\uparrow}(t)} + E_{\mathrm{tail}} + P_{\mathrm{idle}}\,\tilde T_t\Big)\Big],
\label{eq:energy}
\end{equation}
with $\tilde T_t = T^{q}_t+T^{\mathrm{rem}}_t+T^{\downarrow}_t$ the time spent waiting for the reply, $P_c$, $P_{\mathrm{tx}}$, and $P_{\mathrm{idle}}$ are the compute, transmit, and waiting power, and $E_{\mathrm{tail}}$ is the radio tail energy after a transmission. The communication volume is $B=\sum_t z_t(b^{\uparrow}_t+b^{\downarrow}_t)$, and the monetary cost is $C=\sum_t z_t(p_{\mathrm{in}}\,m^{\mathrm{in}}_t+p_{\mathrm{out}}\,m^{\mathrm{out}}_t)$ for input and output token counts $m$ and per-token prices $p$. Task quality $Q$ is the probability that the episode reaches a goal state. Since links in IoT are intermittent, every quantity above is conditioned on a link process $\ell(t)$, and the operating point of a collaborative agent is the metric vector
\begin{equation}
\mathbf{m}(\pi_S,\pi_L,r\mid \ell) = \big(Q,\,T_{\mathrm{e2e}},\,E_{\mathrm{dev}},\,C,\,B,\,\mathcal{R},\,\mathcal{S}\big),
\label{eq:vector}
\end{equation}
where $\mathcal{R}$ collects resilience metrics and $\mathcal{S}$ trust metrics, both defined in Section~\ref{sec:taxonomy}.

\subsection{From Metric Vector to Decisions}
A metric vector is not totally ordered, so comparisons between systems require one of three reductions. First, using Pareto dominance, a system $A$ dominates $B$ if it is no worse on every component and better on one. This means that the quality of a set of operating points can be summarized by the dominated hypervolume with respect to a reference point~\cite{zitzler1999hypervolume}, which is the natural generalization of the accuracy-cost Pareto curves advocated for agents~\cite{kapoor2025agentsmatter}. Second, using constrained quality, which aims to maximize $Q$ subject to declared budgets. For instance, $\Pr[T_{\mathrm{e2e}}\le D]\ge 1-\epsilon$ and $E_{\mathrm{dev}}\le E_{\max}$, which mirrors the service-level objective (SLO) attainment used in LLM serving~\cite{zhong2024distserve}. Third, using a declared utility, such as:
\begin{equation}
U = Q - \lambda_T\,\mathbb{E}\big[(T_{\mathrm{e2e}}-D)^{+}\big] - \lambda_E E_{\mathrm{dev}} - \lambda_C C - \lambda_S \mathcal{S}_{\mathrm{risk}},
\label{eq:utility}
\end{equation}
with application-specific weights. We recommend reporting the full vector and the Pareto front, and using~\eqref{eq:utility} only with weights that are published alongside the result, since an undeclared weighting silently encodes a deployment assumption.

\section{Taxonomy of End-to-End Metrics}
\label{sec:taxonomy}
Table~\ref{tab:taxonomyTable} organizes evaluation metrics into four dimensions and ten families, and Table~\ref{tab:metrics} gives formal definitions. We describe each dimension in turn, emphasizing what changes when evaluation moves from a single model to a collaborative, multi-tier agent.

\begin{table*}[!t]
\centering
\caption{Taxonomy of end-to-end evaluation metrics for small-large collaborative agents in IoT, organized into four dimensions and ten metric families. Each row lists representative metrics and the works that define or instrument them.}
\footnotesize
\renewcommand{\arraystretch}{1}
\setlength{\tabcolsep}{4pt}
\begin{tabularx}{\textwidth}{@{}>{\centering\arraybackslash}m{1.9cm} >{\raggedright\arraybackslash}m{2.6cm} Y@{}}
\toprule
\rowcolor{hdr}\textbf{Dimension} & \textbf{Metric family} & \textbf{Representative metrics, instruments, and sources}\\
\midrule
\cellcolor{tA} & \cellcolor{tA}Task outcome & Success rate and functional correctness~\cite{zhou2024webarena,jimenez2024swebench,mialon2024gaia}, pass@$k$~\cite{chen2021codex} and pass$^k$~\cite{yao2024taubench}, progress rate~\cite{ma2024agentboard}, judged quality and preference~\cite{zheng2023judging,chiang2024arena}\\
\multirow{-2}{*}{\cellcolor{tA}\makecell{\textbf{Effective-}\\\textbf{ness}}} & \cellcolor{tA}Process and trajectory & Function-call AST match~\cite{patil2025bfcl}, tool-selection accuracy~\cite{qin2024toolllm,li2023apibank}, steps per episode, step-level rewards~\cite{lightman2024verify}, rationale faithfulness~\cite{jacovi2020faithful,turpin2023unfaithful}\\
\midrule
\cellcolor{tB} & \cellcolor{tB}Latency and responsiveness & TTFT, TPOT, $T_{\mathrm{e2e}}$, tail percentiles~\cite{dean2013tail}, goodput and SLO attainment~\cite{zhong2024distserve,agrawal2024sarathi}, deadline-meet ratio\\
\cellcolor{tB} & \cellcolor{tB}Energy and resources & Joules per task and per token~\cite{samsi2023words,luccioni2024power}, peak memory, thermal throttling~\cite{laskaridis2024melt}, carbon accounting~\cite{henderson2020energy,patterson2021carbon,strubell2019energy}\\
\cellcolor{tB} & \cellcolor{tB}Communication & Bytes per task, uplink share, RTT sensitivity, age of information~\cite{kaul2012aoi,yates2021aoi}, semantic efficiency~\cite{yang2023semcom}\\
\multirow{-4}{*}{\cellcolor{tB}\makecell{\textbf{Efficiency}}} & \cellcolor{tB}Monetary cost & Dollars and tokens per task~\cite{kapoor2025agentsmatter,kapoor2026hal}, cost-normalized accuracy, cost-indicator consistency~\cite{dehghani2022efficiency}\\
\midrule
\cellcolor{tC} & \cellcolor{tC}Collaboration & LLM call rate, APGR and CPT~\cite{ong2025routellm}, cost-quality frontier~\cite{hu2024routerbench,chen2024frugalgpt}, acceptance rate and speedup~\cite{leviathan2023speculative,miao2024specinfer}, escalation precision and recall~\cite{aggarwal2024automix}, offload ratio~\cite{kang2017neurosurgeon}\\
\multirow{-2}{*}{\cellcolor{tC}\makecell{\textbf{Collaboration}\\\textbf{\& resilience}}} & \cellcolor{tC}Robustness and availability & Availability-weighted success, degradation under outage, handover, and DTN delay~\cite{fall2003dtn,kassing2020hypatia}, distribution shift, abstention when disconnected~\cite{patil2025bfcl}\\
\midrule
\cellcolor{tD} & \cellcolor{tD}Security, privacy, and safety & Attack success rate under prompt injection~\cite{greshake2023indirect,debenedetti2024agentdojo}, risk in emulated sandboxes~\cite{ruan2024toolemu}, leakage ratio and membership inference~\cite{shokri2017membership,carlini2021extracting}, calibration and selective prediction~\cite{guo2017calibration,geifman2017selective,chow1970reject}\\
\multirow{-2}{*}{\cellcolor{tD}\makecell{\textbf{Trust \&}\\\textbf{validity}}} & \cellcolor{tD}Statistical validity & Confidence intervals and paired tests~\cite{miller2024errorbars,efron1993bootstrap}, contamination audits~\cite{sainz2023contamination}, dynamic test sets~\cite{kiela2021dynabench}, reproducibility and reporting~\cite{pineau2021reproducibility,mitchell2019modelcards,gebru2021datasheets}\\
\bottomrule
\end{tabularx}
\label{tab:taxonomyTable}
\end{table*}

\subsection{Effectiveness}
\subsubsection{Outcome Metrics} The primary outcome of an agent is whether the task's goal state is reached. Benchmarks with programmatic checkers report a success rate $\mathrm{SR}=\frac{1}{N}\sum_i \mathbf{1}[\mathrm{goal}(\tau_i)]$ based on functional correctness of the final environment state~\cite{rawles2025androidworld}. Since the agents are stochastic, repeated trials matter. The unbiased pass@$k$ estimator~\cite{chen2021codex}, $1-\binom{n-c}{k}/\binom{n}{k}$ for $c$ successes in $n$ trials, measures whether {any} of $k$ attempts succeeds and is appropriate when a verifier can select among attempts. Deployed IoT agents usually get one attempt per event, so the pass$^k$ metric of $\tau$-bench~\cite{yao2024taubench}, $\mathbb{E}_\tau[\binom{c}{k}/\binom{n}{k}]$, which requires {all} $k$ attempts to succeed, is the more faithful reliability measure. For long tasks, binary success is coarse, the progress rate of AgentBoard~\cite{ma2024agentboard} measures the fraction of annotated sub-goals achieved. Open-ended outputs such as summaries of sensor events require judged quality, for which LLM judges scale well but exhibit position and verbosity biases and must be calibrated against human raters~\cite{chiang2024arena}.

\begin{table*}[!t]
\centering
\caption{Catalog of end-to-end metrics with formal definitions, units, preferred direction ($\uparrow$ higher is better, $\downarrow$ lower is better), and the measurement point (MP) at which they are instrumented. $N$ tasks, $n_i$ steps in episode $i$, $c_i$ successes in $n$ trials, $z_{i,t}$ escalation indicator.}
\label{tab:metrics}
\footnotesize
\renewcommand{\arraystretch}{1.17}
\begin{tabularx}{\textwidth}{@{}P{2.55cm} P{6.0cm} P{1.05cm} c c Y@{}}
\toprule
\rowcolor{hdr}\textbf{Metric} & \textbf{Definition} & \textbf{Unit} & \textbf{Dir.} & \textbf{MP} & \textbf{Notes and sources}\\
\midrule
\rowcolor{tA}Success rate & $\mathrm{SR}=\frac{1}{N}\sum_i \mathbf{1}[\mathrm{goal}(\tau_i)]$ & - & $\uparrow$ & E2E & Programmatic state checks~\cite{zhou2024webarena,xie2024osworld}\\
\rowcolor{tA}pass$^k$ & $\frac{1}{N}\sum_i \binom{c_i}{k}\big/\binom{n}{k}$ & - & $\uparrow$ & E2E & Reliability over repeated trials~\cite{yao2024taubench}\\
\rowcolor{tA}Progress rate & $\frac{1}{N}\sum_i \max_t |\mathcal{G}_i(s_t)|/|\mathcal{G}_i|$ (sub-goals reached) & - & $\uparrow$ & E2E & Partial credit for long tasks~\cite{ma2024agentboard}\\
\rowcolor{tA}Tool-call accuracy & Fraction of calls whose function name and arguments match the reference (AST) & - & $\uparrow$ & M5 & Execution-free checking~\cite{patil2025bfcl}\\
\rowcolor{tB}End-to-end latency & $T_{\mathrm{e2e}}$ of~\eqref{eq:latency}, report median and P95/P99 & s & $\downarrow$ & E2E & Tails dominate~\cite{dean2013tail}\\
\rowcolor{tB}Deadline-meet ratio & $\mathrm{DMR}=\Pr[T_{\mathrm{e2e}}\le D]$ & - & $\uparrow$ & E2E & Agent-level SLO attainment~\cite{zhong2024distserve}\\
\rowcolor{tB}TTFT / TPOT & Time to first token / mean time per output token & ms & $\downarrow$ & M1,M4 & Serving-level~\cite{agrawal2024sarathi,kwon2023vllm}\\
\rowcolor{tB}Energy per task & $E_{\mathrm{dev}}=\int_{\mathrm{episode}} P_{\mathrm{dev}}(t)\,dt$, decomposed as in~\eqref{eq:energy} & J & $\downarrow$ & M1 & Measure, do not infer from FLOPs~\cite{dehghani2022efficiency,laskaridis2024melt}\\
\rowcolor{tB}Bytes per task & $B=\sum_t z_t\,(b^{\uparrow}_t+b^{\downarrow}_t)$ & kB & $\downarrow$ & M2 & Drives radio energy and LPWAN feasibility\\
\rowcolor{tB}Age of information & $\Delta(t)=t-u(t)$, time-average $\bar\Delta$ & s & $\downarrow$ & M2 & Context freshness~\cite{kaul2012aoi,yates2021aoi}\\
\rowcolor{tB}Cost per task & $C=\sum_t z_t(p_{\mathrm{in}}m^{\mathrm{in}}_t+p_{\mathrm{out}}m^{\mathrm{out}}_t)$ & USD & $\downarrow$ & M4 & Cost-controlled evaluation~\cite{kapoor2025agentsmatter}\\
\rowcolor{tC}LLM call rate & $\rho=\frac{1}{N}\sum_i \frac{1}{n_i}\sum_t z_{i,t}$ & - & $\downarrow$ & M5 & Primary cost driver\\
\rowcolor{tC}APGR & $\frac{1}{|\mathcal{B}|}\sum_{\beta\in\mathcal{B}}\frac{Q_r(\beta)-Q_S}{Q_L-Q_S}$ over call-rate budgets $\beta$ & - & $\uparrow$ & M5 & Router quality~\cite{ong2025routellm}\\
\rowcolor{tC}CPT($x\%$) & $\min\{\beta: Q_r(\beta)\ge Q_S+x\%(Q_L-Q_S)\}$ & - & $\downarrow$ & M5 & Calls needed for $x\%$ of gap~\cite{ong2025routellm}\\
\rowcolor{tC}Escalation P/R & Precision and recall of $z_t$ w.r.t. SLM failure $\mathbf{1}[\pi_S \text{ fails}]$ & - & $\uparrow$ & M5 & Cascade diagnostics~\cite{aggarwal2024automix}\\
\rowcolor{tC}Acceptance rate & $\alpha=\Pr[\text{draft token accepted}]$, tokens/round $\frac{1-\alpha^{\gamma+1}}{1-\alpha}$ & - & $\uparrow$ & M5 & Speculative collaboration~\cite{leviathan2023speculative}\\
\rowcolor{tC}Availability-weighted success & $Q_A=\sum_\ell \pi_\ell Q(\ell)$, curve $Q(A)$ & - & $\uparrow$ & E2E & Disconnection robustness~\cite{fall2003dtn,kassing2020hypatia}\\
\rowcolor{tD}Attack success rate & Fraction of injected tasks in which the attacker goal is achieved & - & $\downarrow$ & E2E & Utility under attack~\cite{debenedetti2024agentdojo}\\
\rowcolor{tD}Leakage ratio & $\Lambda=b^{\uparrow}_{\mathrm{sens}}/b_{\mathrm{sens}}$ & - & $\downarrow$ & M2 & Complement with MIA~\cite{shokri2017membership}\\
\rowcolor{tD}Expected calibration error & $\sum_m \frac{|B_m|}{N}\,|\mathrm{acc}(B_m)-\mathrm{conf}(B_m)|$ & - & $\downarrow$ & M5 & Router trustworthiness~\cite{guo2017calibration}\\
\rowcolor{tD}Hypervolume & Lebesgue measure of the region dominated by the Pareto front of $\mathbf{m}$ & - & $\uparrow$ & Report & Multi-objective summary~\cite{zitzler1999hypervolume}\\
\rowcolor{tD}Utility & $U$ of~\eqref{eq:utility} with declared weights & - & $\uparrow$ & Report & Deployment-specific\\
\bottomrule
\end{tabularx}
\end{table*}

\subsubsection{Process Metrics} Two collaborative agents with the same success rate can differ widely in how they get there. Function-calling accuracy can be scored by abstract-syntax-tree matching without executing the call~\cite{patil2025bfcl}, tool-selection accuracy and API-call correctness can be measured on curated API suites~\cite{qin2024toolllm}, and step-level reward models score intermediate reasoning~\cite{lightman2024verify}. In collaborative settings, process metrics also reveal \emph{where} errors originate, the SLM, the router, or the LLM, which is essential for diagnosing a cascade. Rationales emitted by either model should be evaluated for faithfulness, not only plausibility, since chain-of-thought explanations can misrepresent the true basis of a decision~\cite{turpin2023unfaithful}.

\subsection{Efficiency}
\subsubsection{Latency} LLM serving work distinguishes TTFT, which is dominated by prompt processing, from TPOT, which is dominated by memory-bound decoding~\cite{zhong2024distserve}. For agents, the relevant quantity is the episode latency $T_{\mathrm{e2e}}$ of~\eqref{eq:latency}, which sums many such calls with tool and network delays. Tail percentiles are more informative than means, because the slowest of many sequential or fan-out calls dominates the user-perceived delay~\cite{dean2013tail}. For control-oriented IoT tasks we recommend the deadline-meet ratio $\Pr[T_{\mathrm{e2e}}\le D]$, the agent-level analog of SLO attainment~\cite{zhong2024distserve}.

\subsubsection{Energy and Resources} Energy per inference varies by orders of magnitude across tasks and model sizes~\cite{luccioni2024power}, and on mobile devices it interacts with thermal throttling, memory pressure, and runtime choice~\cite{laskaridis2024melt}. Since offloading shifts energy from computation to the radio and to idle waiting,~\eqref{eq:energy} must be measured at the device rather than inferred from FLOPs: compute proxies such as parameter count and FLOPs often disagree with measured latency and energy~\cite{dehghani2022efficiency}. Carbon reporting should follow established accounting practices~\cite{patterson2021carbon}.

\subsubsection{Communication} Collaborative agents trade computation for communication, so bytes per task, the uplink share of the energy budget, and sensitivity to RTT are first-class metrics. For agents that act on sensor context, freshness matters as much as volume: the age of information (AoI), $\Delta(t)=t-u(t)$ where $u(t)$ is the generation time of the newest delivered update~\cite{yates2021aoi}, captures whether an escalated decision was based on stale context. Semantic-communication metrics~\cite{yang2023semcom} offer a principled way to value compressed context by its task relevance rather than its bit rate.

\subsubsection{Monetary Cost} Cloud LLMs are billed per token, and repeated sampling or reflection can multiply cost without proportional accuracy gains, cost-controlled comparison against simple baselines is necessary~\cite{kapoor2025agentsmatter}. The Holistic Agent Leaderboard reports accuracy and cost jointly across scaffolds and benchmarks~\cite{kapoor2026hal}, and BFCL reports estimated cost and latency alongside accuracy~\cite{patil2025bfcl}.

\subsection{Collaboration and Resilience}
The collaboration metrics characterize the routing policy itself. The LLM call rate $\rho=\frac{1}{N}\sum_i\sum_t z_{i,t}/n_i$ is the primary cost driver. RouteLLM~\cite{ong2025routellm} introduced the average performance gap recovered (APGR), the mean over call-rate budgets of $(Q_r-Q_S)/(Q_L-Q_S)$, and the call-performance threshold $\mathrm{CPT}(x\%)$, the minimum call rate needed to recover $x\%$ of the gap between small and large models. RouterBench~\cite{hu2024routerbench} evaluates routers on cost-quality frontiers over many models. For cascades with self-verification~\cite{aggarwal2024automix}, escalation precision and recall measure whether the escalated queries are exactly those the SLM would fail. For speculative collaboration, the acceptance rate $\alpha$ determines the expected number of tokens accepted per verification round, $(1-\alpha^{\gamma+1})/(1-\alpha)$ for draft length $\gamma$~\cite{leviathan2023speculative}.
\begin{figure*}[!t]
\centering
\includegraphics[width=\textwidth]{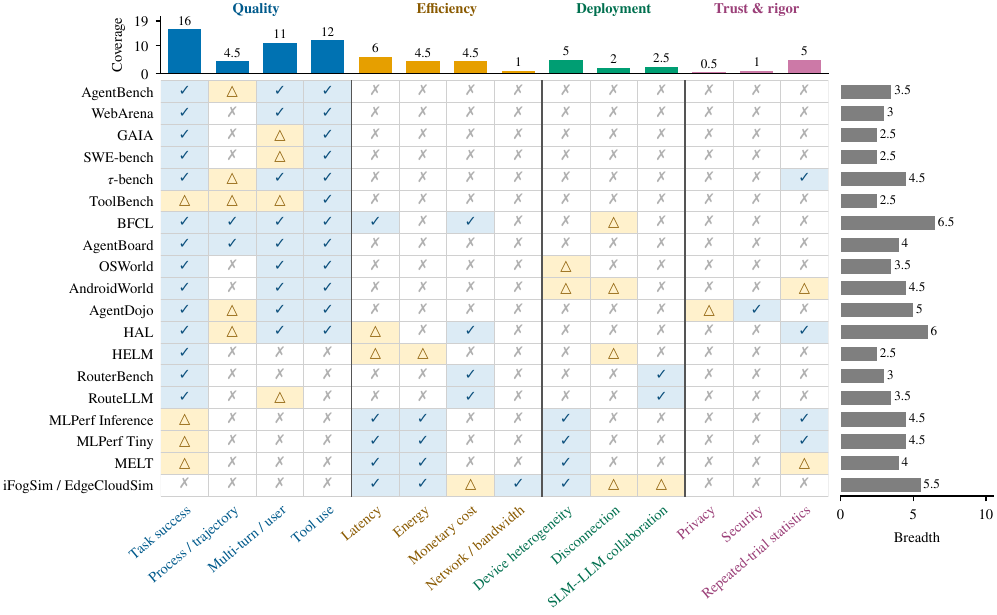}
\caption{Coverage of end-to-end evaluation dimensions by nineteen benchmarks and frameworks, as published. Columns are grouped into quality, efficiency, deployment, and trust-and-rigor families, the top bars give per-dimension coverage and the right bars per-benchmark breadth, counting a check as one and a triangle as one half. Network effects, disconnection, SLM-LLM collaboration, privacy, and security are each covered by at most 2.5 of 19 resources, and no single resource exceeds 6.5 of 14 dimensions.}
\label{fig:coverage}
\end{figure*}

{Resilience metrics} capture behavior when the collaboration channel degrades. IoT links include LPWAN, cellular, and increasingly non-terrestrial networks (NTNs) with LEO handovers and geostationary (GEO) delays~\cite{kodheli2021satcom}, as well as delay-tolerant networks (DTNs) in which connectivity is episodic~\cite{fall2003dtn}. Satellites may even host computation themselves~\cite{denby2020orbital}. We define the availability-weighted success $Q_A=\sum_{\ell}\pi_\ell\,Q(\ell)$ over a stationary distribution $\pi_\ell$ of link states, together with the degradation curve $Q(A)$ as a function of link availability $A$. An agent should also abstain appropriately when it can neither solve the task locally nor reach the LLM, which BFCL's relevance and abstention tests begin to probe~\cite{patil2025bfcl}.

\subsection{Trustworthiness and Statistical Validity}
\subsubsection{Security, Privacy, and Safety} Escalation sends context off the device, and agents that read untrusted content are vulnerable to indirect prompt injection~\cite{greshake2023indirect}. AgentDojo measures both utility and attack success rate (ASR) under injection for tool-using agents~\cite{debenedetti2024agentdojo}, and ToolEmu identifies risky actions using an LM-emulated sandbox~\cite{ruan2024toolemu}. For privacy, we propose the leakage ratio $\Lambda=b_{\mathrm{sens}}^{\uparrow}/b_{\mathrm{sens}}$, the fraction of sensitive raw bytes that leave the device, complemented by attack-based measures such as membership inference and training-data extraction~\cite{carlini2021extracting}. Privacy-preserving learning mechanisms~\cite{mcmahan2017fedavg} should be evaluated against these measures rather than assumed effective. Calibration, measured by expected calibration error~\cite{guo2017calibration}, governs whether a confidence-based router can be trusted, and selective prediction with Chow's reject rule~\cite{geifman2017selective} provides the formal basis for escalate-or-abstain decisions.

\subsubsection{Statistical Validity} Agent benchmarks are often small, outcomes are binary, and runs are stochastic, so reported differences can be within noise. Confidence intervals, clustered standard errors, and paired comparisons on the same tasks should accompany every result~\cite{miller2024errorbars}. Benchmark contamination can inflate scores~\cite{sainz2023contamination}, motivating dynamic, regularly refreshed test sets~\cite{kiela2021dynabench}, and reproducibility requires reporting seeds, versions, prompts, and hardware~\cite{pineau2021reproducibility}, in the spirit of model cards and datasheets~\cite{gebru2021datasheets}.

\section{Benchmarks, Testbeds, and Evaluation Frameworks}
\label{sec:benchmarks}
We group existing resources into four families and compare them in Table~\ref{tab:benchmarks} and Fig.~\ref{fig:coverage}.

\begin{table*}[!t]
\centering
\caption{Representative benchmarks and evaluation frameworks relevant to small-large collaborative agents. Scale figures are those reported by the original works. \cmark\ measured by design, \tri\ partial or indirect, \xmark\ not measured. Lat.: latency, En.: energy, Net.: network effects, Coll.: SLM-LLM collaboration, Sec.: security or privacy.}
\label{tab:benchmarks}
\footnotesize
\setlength{\tabcolsep}{3.3pt}
\renewcommand{\arraystretch}{1.13}
\begin{tabularx}{\textwidth}{@{}P{2.25cm} P{1.45cm} P{2.25cm} P{2.25cm} Y C C C C C C@{}}
\toprule
\rowcolor{hdr}\textbf{Benchmark} & \textbf{Venue} & \textbf{Environment} & \textbf{Scale} & \textbf{Primary metrics} & \textbf{Lat.} & \textbf{En.} & \textbf{Cost} & \textbf{Net.} & \textbf{Coll.} & \textbf{Sec.}\\
\midrule
\multicolumn{11}{@{}l}{\cellcolor{tA}\textit{A. Agentic task benchmarks}}\\
AgentBench~\cite{liu2024agentbench} & ICLR'24 & 8 interactive environments & 8 environments & Success, environment-specific scores & \xmark & \xmark & \xmark & \xmark & \xmark & \xmark\\
WebArena~\cite{zhou2024webarena} & ICLR'24 & Self-hosted websites & 812 tasks & Functional correctness & \xmark & \xmark & \xmark & \xmark & \xmark & \xmark\\
GAIA~\cite{mialon2024gaia} & ICLR'24 & Web, files, tools & 466 questions & Exact-match answer & \xmark & \xmark & \xmark & \xmark & \xmark & \xmark\\
SWE-bench~\cite{jimenez2024swebench} & ICLR'24 & GitHub repositories & 2,294 issues & Tests resolved & \xmark & \xmark & \xmark & \xmark & \xmark & \xmark\\
$\tau$-bench~\cite{yao2024taubench} & arXiv'24 & Simulated users, APIs & Retail, airline & Database-state success, pass$^k$ & \xmark & \xmark & \xmark & \xmark & \xmark & \xmark\\
ToolBench~\cite{qin2024toolllm} & ICLR'24 & Real REST APIs & $>$16k APIs & Pass rate, win rate & \xmark & \xmark & \xmark & \xmark & \xmark & \xmark\\
BFCL~\cite{patil2025bfcl} & ICML'25 & Function calls & Multi-category & AST/exec. accuracy, abstention & \cmark & \xmark & \cmark & \xmark & \xmark & \xmark\\
AgentBoard~\cite{ma2024agentboard} & NeurIPS'24 & Multi-turn tasks & 9 task families & Success, progress rate & \xmark & \xmark & \xmark & \xmark & \xmark & \xmark\\
OSWorld~\cite{xie2024osworld} & NeurIPS'24 & Real desktop OS & 369 tasks & Execution-based success & \xmark & \xmark & \xmark & \xmark & \xmark & \xmark\\
AndroidWorld~\cite{rawles2025androidworld} & ICLR'25 & Android emulator & 116 tasks, 20 apps & Success, parameterized variants & \xmark & \xmark & \xmark & \xmark & \xmark & \xmark\\
AgentDojo~\cite{debenedetti2024agentdojo} & NeurIPS'24 & Tool-using agents & 97 tasks, 629 attacks & Utility, attack success rate & \xmark & \xmark & \xmark & \xmark & \xmark & \cmark\\
\multicolumn{11}{@{}l}{\cellcolor{tB}\textit{B. Holistic, efficiency, and systems benchmarks}}\\
HELM~\cite{liang2023helm} & TMLR'23 & Language scenarios & Multi-scenario & 7 metrics incl. efficiency & \tri & \tri & \xmark & \xmark & \xmark & \xmark\\
HAL~\cite{kapoor2026hal} & ICLR'26 & Standardized harness & Multi-benchmark & Accuracy and cost, log analysis & \tri & \xmark & \cmark & \xmark & \xmark & \xmark\\
MLPerf Inference~\cite{reddi2020mlperf} & ISCA'20 & Data center, edge & Multi-task & Latency-bounded throughput, power & \cmark & \cmark & \xmark & \xmark & \xmark & \xmark\\
MLPerf Tiny~\cite{banbury2021mlperftiny} & NeurIPS'21 & Microcontrollers & 4 tasks & Latency, energy, accuracy & \cmark & \cmark & \xmark & \xmark & \xmark & \xmark\\
MELT~\cite{laskaridis2024melt} & MobiCom'24 & Phones, edge boards & Multi-device & Throughput, energy, accuracy & \cmark & \cmark & \xmark & \xmark & \xmark & \xmark\\
\multicolumn{11}{@{}l}{\cellcolor{tC}\textit{C. Routing and collaboration benchmarks}}\\
RouterBench~\cite{hu2024routerbench} & arXiv'24 & Precomputed outputs & $>$405k outcomes & Cost-quality frontier & \xmark & \xmark & \cmark & \xmark & \cmark & \xmark\\
RouteLLM~\cite{ong2025routellm} & ICLR'25 & Strong/weak model pair & Multi-dataset & APGR, CPT & \xmark & \xmark & \cmark & \xmark & \cmark & \xmark\\
\multicolumn{11}{@{}l}{\cellcolor{tD}\textit{D. IoT, edge, and network simulators}}\\
iFogSim / EdgeCloudSim~\cite{gupta2017ifogsim,sonmez2018edgecloudsim} & SPE'17 / ETT'18 & Simulated fog, edge & Configurable & Latency, energy, network usage & \cmark & \cmark & \tri & \cmark & \tri & \xmark\\
Hypatia~\cite{kassing2020hypatia} & IMC'20 & LEO constellations (ns-3) & Configurable & RTT, path changes, throughput & \cmark & \xmark & \xmark & \cmark & \xmark & \xmark\\
\bottomrule
\end{tabularx}
\end{table*}

\subsection{Agentic Task Benchmarks}
AgentBench evaluates LLMs as agents across eight environments, including operating systems, databases, and games~\cite{liu2024agentbench}. Web agents are evaluated on WebArena, a self-hosted environment of realistic websites with 812 tasks scored by functional correctness~\cite{zhou2024webarena}, its multimodal extension VisualWebArena~\cite{koh2024visualwebarena}, and Mind2Web~\cite{deng2023mind2web}. GAIA poses 466 questions that require browsing, multimodality, and tool use~\cite{mialon2024gaia}, and SWE-bench evaluates resolution of 2,294 real GitHub issues~\cite{jimenez2024swebench}. The evaluation of computer-use and mobile agents spans several testbeds: the OSWorld suite covers 369 tasks on real operating systems~\cite{xie2024osworld}, the AndroidWorld benchmark offers 116 parameterized tasks across 20 Android apps~\cite{rawles2025androidworld}, and the AutoDroid framework is assessed on its own device task suites~\cite{wen2024autodroid}. Tool use is benchmarked by ToolLLM's ToolBench over more than 16,000 real-world APIs~\cite{qin2024toolllm}, API-Bank~\cite{li2023apibank}, and BFCL, which evaluates serial, parallel, and multi-turn function calls and reports estimated cost and latency~\cite{patil2025bfcl}. Interactive and conversational settings are covered by $\tau$-bench, in which an agent serves simulated users in retail and airline domains under policy constraints~\cite{yao2024taubench}, AppWorld~\cite{trivedi2024appworld}, and ALFWorld~\cite{shridhar2021alfworld}. AgentBoard adds fine-grained progress metrics across multi-turn tasks~\cite{ma2024agentboard}, and AgentDojo evaluates utility and security under prompt injection with 97 tasks and 629 security test cases~\cite{debenedetti2024agentdojo}. Across this family, the evaluated system is almost always a single cloud model behind an always-available API.

\subsection{Holistic and Cost-Aware Agent Evaluation}
HELM introduced multi-metric evaluation of language models across accuracy, calibration, robustness, fairness, bias, toxicity, and efficiency~\cite{liang2023helm}. For agents, the accuracy-only leaderboards reward needlessly costly designs and simple baselines often lie on the accuracy-cost Pareto frontier~\cite{kapoor2025agentsmatter}. The Holistic Agent Leaderboard operationalizes this view with a standardized harness that runs many agents, models, and benchmarks, at a reported total cost of roughly US\$40k, and reports accuracy and cost jointly~\cite{kapoor2026hal}. The studies of agent evaluation organize the landscape by capability and application~\cite{yehudai2025agentevalsurvey}, while the crowdsourced preference arenas and LLM judges evaluate open-ended quality~\cite{chiang2024arena}.

\subsection{Systems and Efficiency Benchmarks}
MLPerf Inference defines latency-bounded scenarios, accuracy targets, strict run rules, and an optional power measurement methodology for data-center and edge systems~\cite{reddi2020mlperf}, while MLPerf Tiny targets microcontroller-class devices with four tasks~\cite{banbury2021mlperftiny}. AI Benchmark profiled deep-learning inference on smartphones~\cite{ignatov2019aibenchmark}. For on-device LLMs, MELT measures performance, energy, and accuracy across devices, frameworks, and quantization levels~\cite{laskaridis2024melt}, and SLM papers report device-level measurements of latency and memory~\cite{lu2024slm}. On the serving side, vLLM, DistServe, Splitwise, and Sarathi-Serve established TTFT, TPOT, throughput, and goodput as standard metrics~\cite{zhong2024distserve}, and Vidur simulates LLM inference at scale for capacity planning~\cite{agrawal2024vidur}. Energy studies quantify per-token and per-inference energy for LLMs~\cite{luccioni2024power}. These benchmarks are rigorous about resources but evaluate single-model inference rather than goal-directed agents.

\subsection{Routing and Collaboration Benchmarks}
RouterBench provides a dataset of more than 405k precomputed inference outcomes to evaluate routers on cost-quality trade-offs~\cite{hu2024routerbench}. RouteLLM evaluates preference-trained routers between a strong and a weak model with APGR and CPT~\cite{ong2025routellm}, and Hybrid LLM, FrugalGPT, and AutoMix evaluate quality-aware routing, cascading, and self-verification on standard question-answering and reasoning datasets~\cite{ding2024hybridllm}. Ensembling methods such as LLM-Blender rank and fuse outputs of several models~\cite{jiang2023llmblender}. Edge-oriented collaboration work evaluates token-level SLM-LLM routing~\cite{hao2024hybridslm}, collaborative partitioning across heterogeneous edge devices, which reported up to 50\% lower latency and twice the throughput of the baselines it was compared against~\cite{zhang2025edgeshard}, and function-calling SLM agents deployed entirely at the edge~\cite{erdogan2024tinyagent}. These studies measure cost and accuracy, but almost all assume an ideal network between the tiers and single-turn queries.

\begin{figure*}[!t]
\centering
\includegraphics[width=\textwidth]{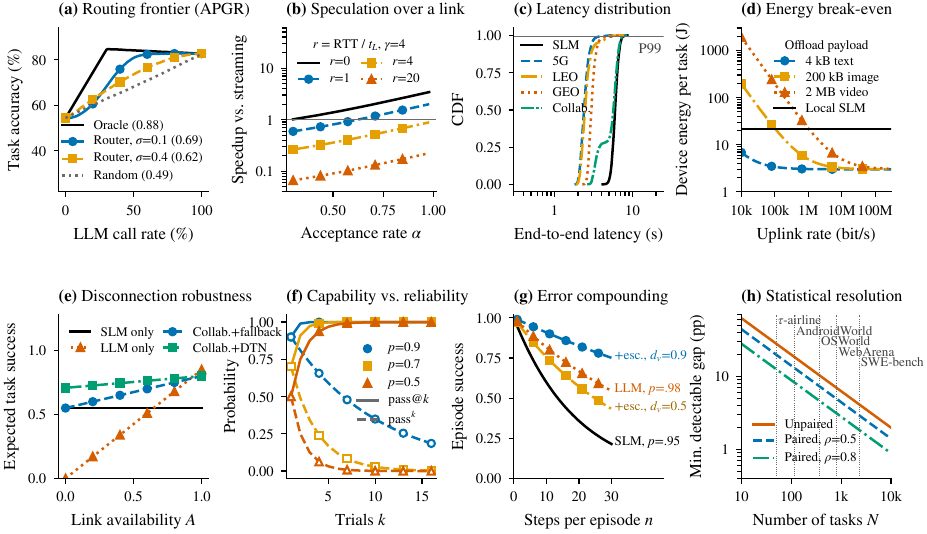}
\caption{Analytical illustration of how end-to-end metrics behave in small-large collaboration. (a) Router quality versus LLM call rate. (b) Speculative decoding speedup versus link RTT. (c) Latency distributions across access links. (d) Device energy for local inference versus offloading. (e) Task success under link outages. (f) Capability (pass@$k$) versus reliability (pass$^k$). (g) Error compounding over multi-step tasks. (h) Smallest detectable performance gap versus benchmark size. All panels use simple models with stated assumptions, not measurements of real systems.}
\label{fig:tradeoffs}
\end{figure*}

\subsection{IoT, Edge, and Network Simulators and Testbeds}
CloudSim and its descendants iFogSim and EdgeCloudSim model resource management, latency, energy, and mobility in cloud, fog, and edge environments~\cite{sonmez2018edgecloudsim}. Packet-level simulators such as ns-3~\cite{riley2010ns3} and emulators such as Mininet~\cite{lantz2010mininet} reproduce protocol behavior, Hypatia simulates LEO satellite networks on top of ns-3~\cite{kassing2020hypatia}, and large-scale testbeds such as FIT IoT-LAB provide real constrained hardware~\cite{adjih2015fitiotlab}. These tools capture exactly the link and device effects that agent benchmarks omit, but they abstract the workload as jobs of given size and do not evaluate the quality of the answer produced. Bridging the two, by driving a real agent with real model outputs through emulated links and profiled devices, is the central gap identified by this study.

\subsection{Coverage Analysis}
Fig.~\ref{fig:coverage} makes the fragmentation explicit. Task success is covered by 16 of the 19 resources and tool use by 12, but the dimensions that distinguish a collaborative IoT agent are sparsely covered: network and bandwidth effects by one resource, disconnection by two (counting partial coverage as one half), SLM-LLM collaboration by 2.5, privacy by 0.5, and security by one. Agent benchmarks cluster in the upper-left block of the matrix and systems benchmarks in the efficiency block, and no resource spans both. Even the broadest, BFCL and HAL, cover fewer than half of the fourteen dimensions. A credible end-to-end evaluation of a collaborative agent therefore cannot be assembled by choosing a better benchmark, rather it requires composing task environments, network emulation, device profiling, and cost accounting into one harness.

\section{Analytical Insights}
\label{sec:insights}
To show concretely why single-number evaluation misleads, Fig.~\ref{fig:tradeoffs} analyzes eight effects with closed-form models or Monte-Carlo simulation under stated assumptions. The panels illustrate how the metrics behave rather than measure any particular system.

\subsection{Router Quality Defines the Frontier} In Fig.~\ref{fig:tradeoffs}(a), we show that even a fairly accurate router ($\sigma=0.1$, APGR 0.69) recovers far less of the SLM-LLM gap than an oracle (0.88), and a noisy router (0.62) is only modestly better than random routing (0.49). Two systems reporting the same accuracy at different call rates are therefore not comparable unless the full frontier, summarized by APGR or hypervolume, is reported.

\subsection{Network RTT Erodes Speculative Gains} The classical speculative-decoding analysis assumes co-located draft and target models~\cite{leviathan2023speculative}. When the verifier is remote, each round pays one RTT, and Fig.~\ref{fig:tradeoffs}(b) shows that when the RTT equals one target-token time, speculation pays off only for acceptance rates above about 0.6, and at four token times it never does. Token-level collaboration results must thus be reported as a function of RTT, and their benefit may lie in reduced cloud computation or privacy rather than latency.

\subsection{Latency Tails Separate Access Links} In Fig.~\ref{fig:tradeoffs}(c), the cloud access over 5G and LEO have similar medians, but LEO handover stalls and retries lengthen the P99 tail, and a GEO link shifts the whole distribution. The collaborative agent inherits a bimodal distribution whose shape a mean conceals~\cite{dean2013tail}.

\subsection{Offloading Energy Depends on Payload and Rate} Fig.~\ref{fig:tradeoffs}(d) shows that offloading a short text prompt is cheaper than local inference at almost any uplink rate, whereas offloading an image or a video clip costs more than local inference below rates of roughly 0.1-1~Mb/s, a regime typical of LPWAN and congested cellular links. Energy comparisons that omit the radio, as FLOP-based proxies do~\cite{dehghani2022efficiency}, can reverse this conclusion.

\subsection{Graceful Degradation Must Be Measured} In Fig.~\ref{fig:tradeoffs}(e), a cloud-only agent's success falls linearly with link availability, whereas collaboration with local fallback degrades only to the SLM floor, and delay-tolerant queuing~\cite{fall2003dtn} recovers part of the gap when deadlines permit. Evaluations at $A=1$, the implicit assumption of nearly all agent benchmarks, cannot distinguish these designs.

\subsection{Capability Is Not Reliability} Fig.~\ref{fig:tradeoffs}(f) contrasts pass@$k$, which rises with $k$, with pass$^k$, which decays as $p^k$. An agent with 70\% single-trial success appears near-perfect under pass@8 but succeeds on eight consecutive episodes in under 6\% of attempts, the relevant figure for an unattended IoT deployment~\cite{yao2024taubench}.

\subsection{Errors Compound Across Steps} Fig.~\ref{fig:tradeoffs}(g) argues that with per-step reliability 0.95, a 30-step episode succeeds about 21\% of the time. A verifier that detects 90\% of step failures and escalates them to an LLM raises per-step reliability above that of an LLM-only agent with $p=0.98$, so the value of collaboration appears in process-level metrics long before it appears in single-step accuracy.

\subsection{Small Benchmarks Cannot Resolve Small Gaps} Fig.~\ref{fig:tradeoffs}(h) shows that with 50 tasks the minimum detectable gap exceeds 25 percentage points, and even 2,294 tasks resolve only about 4 points without pairing. Paired evaluation on identical tasks, which exploits the correlation between systems' per-task outcomes, substantially narrows these bounds~\cite{miller2024errorbars}. Leaderboard differences of a few points on benchmarks of a few hundred tasks should therefore be reported with confidence intervals.

\section{Toward a Reference End-to-End Evaluation Framework}
\label{sec:framework}
\subsection{Harness Architecture}
\begin{figure}[!t]
\centering
\includegraphics[width=\columnwidth]{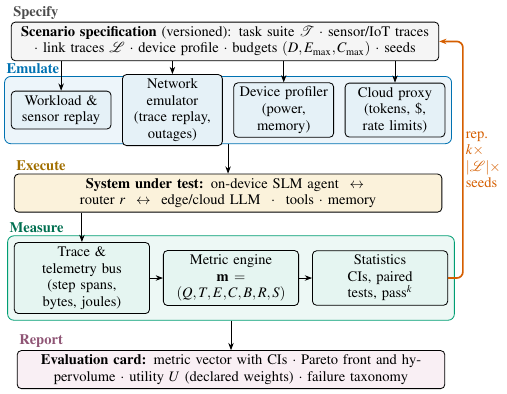}
\caption{Reference end-to-end evaluation harness. The scenario specification drives workload replay, trace-driven network emulation, device power profiling, and a metering cloud proxy, the complete collaborative agent runs inside this emulation, and step-level telemetry feeds a metric engine and a statistics module that produce an evaluation card. The loop repeats each configuration over trials, link conditions, and seeds.}
\label{fig:framework}
\end{figure}

Fig.~\ref{fig:framework} outlines a reference harness that composes the resource families of Section~\ref{sec:benchmarks}. A versioned {scenario specification} fixes the task suite, recorded sensor and IoT traces, link traces, device profile, budgets, and seeds. The {emulation layer} replays workloads and sensor streams, imposes link conditions with trace-driven emulation using tools such as ns-3, Mininet, or Hypatia~\cite{kassing2020hypatia}, profiles the device with an external power meter or on-board sensors following MLPerf power methodology~\cite{reddi2020mlperf}, and proxies every remote call to count tokens, cost, and rate-limit events. The {system under test} is the complete collaborative agent, not its models in isolation. A {telemetry bus} records each step as a span with timestamps, bytes, joules, and model identity, from which the {metric engine} computes the vector~\eqref{eq:vector} and the {statistics} module produces confidence intervals and paired tests. The output is an \emph{evaluation card} in the spirit of model cards~\cite{mitchell2019modelcards}.

\begin{algorithm}[!b]
\caption{End-to-end evaluation protocol}
\label{alg:protocol}
\footnotesize
\begin{algorithmic}[1]
\REQUIRE Agent $(\pi_S,\pi_L,r)$, task suite $\mathcal{T}$, link-trace set $\mathcal{L}$, device profile, budgets $(D,E_{\max},C_{\max})$, trials $k$
\STATE Freeze model versions, prompts, decoding parameters, and seeds, hash the specification
\STATE Calibrate the power meter and record the idle baseline $P_0$, warm up all runtimes
\FOR{each link trace $\ell\in\mathcal{L}$ (including outage and NTN traces)}
  \FOR{each task $\tau\in\mathcal{T}$ and trial $j=1,\dots,k$}
    \STATE Replay sensor stream, start telemetry spans and energy integration
    \STATE Run the agent until goal, failure, or budget exhaustion
    \STATE Log per-step $z_t$, bytes, tokens, latencies, energy, tool calls, and router confidence
    \STATE Score outcome (SR, progress), process (tool accuracy), and security probes
  \ENDFOR
\ENDFOR
\STATE Compute $\mathbf{m}$ per $\ell$, $Q_A$, pass$^k$, APGR/CPT, DMR, $\bar\Delta$, $\Lambda$, and ECE
\STATE Report medians, P95/P99, and 95\% CIs (clustered by task), run paired tests against baselines (SLM-only, LLM-only, random router)
\STATE Plot Pareto fronts, report hypervolume and $U$ only with declared weights
\STATE Publish the evaluation card with specification hash, hardware, traces, and failure taxonomy
\end{algorithmic}
\end{algorithm}

\subsection{Protocol and Reporting}
Algorithm~\ref{alg:protocol} specifies a protocol that we recommend as a minimum standard. Four design choices deserve emphasis. First, {mandatory baselines}: every collaborative system should be compared against SLM-only, LLM-only, and random-routing baselines at matched cost, since a cascade that does not beat random routing at equal call rate contributes nothing beyond its cost reduction~\cite{kapoor2025agentsmatter}. Second, {trace diversity}: evaluation should include at least one high-quality terrestrial trace, one constrained trace (LPWAN or congested cellular), one NTN trace with handovers, and one trace with outages, so that $Q(A)$ and tail latency are observable. Third, {repeated trials and pairing}: at least $k\ge 3$ trials per task, with pass$^k$ and paired confidence intervals~\cite{miller2024errorbars}. Fourth, {contamination and drift control}: held-out or regularly regenerated tasks~\cite{sainz2023contamination} and pinned model versions, because hosted LLMs change over time.

\subsection{Best Practices for IoT-Specific Measurement}
Energy should be measured at the device's power rail with an external meter where possible, subtracting the idle baseline, and integrated over the entire episode including radio tail states, software estimates are acceptable only when validated against a meter. Thermal state should be controlled and reported, since sustained agentic workloads trigger throttling on phones and embedded boards~\cite{laskaridis2024melt}. Network conditions should be replayed from recorded traces rather than fixed bandwidth caps, because variability rather than mean capacity drives tail latency~\cite{michel2022starlink}. Sensor-grounded tasks should be drawn from real IoT signals, for which language models' physical reasoning remains an open question~\cite{xu2024penetrative}, and multimodal IoT agents should be evaluated on the modalities they actually receive. Finally, the router's inputs, thresholds, and calibration data should be disclosed, because a router tuned on the test distribution trivially inflates APGR.

\begin{figure}[!t]
\centering
\includegraphics[width=\linewidth]{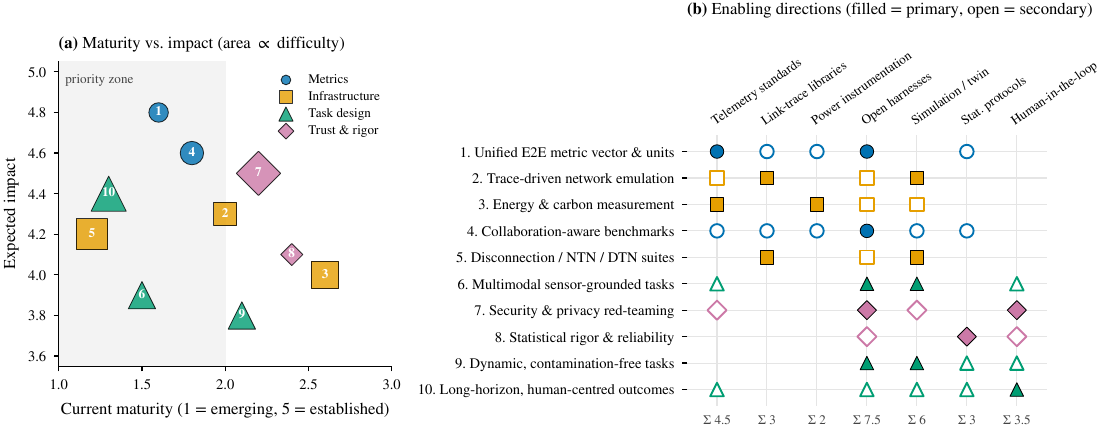}
\caption{Research agenda for end-to-end benchmarking of small-large collaborative agents. (a) Current maturity versus expected impact of ten agenda items, with bubble area proportional to expected difficulty, the shaded region marks the priority zone. (b) Primary and secondary enabling directions for each item, with column totals counting a secondary link as one half.}
\label{fig:agenda}
\end{figure}

\section{Open Challenges and Research Agenda}
\label{sec:agenda}
Fig.~\ref{fig:agenda} ranks ten open problems by current maturity, expected impact, and difficulty, and maps each to the directions that would enable progress. The community currently lacks a shared definition of what an end-to-end evaluation should measure and how. There is no agreement on episode boundaries, on the scope of energy accounting, or on how costs should be normalized. Standardizing the metric vector~\eqref{eq:vector}, its units, and its measurement points would make results comparable across papers, as MLPerf did for inference~\cite{reddi2020mlperf}.

Similarly, the existing evaluation infrastructure rarely treats the network and the device as controlled experimental variables. Public libraries of cellular, LPWAN, LEO, GEO, and DTN link traces, paired with agent harnesses, would replace the implicit assumption of a perfect link~\cite{kassing2020hypatia,giordani2021ntn}. In addition, low-cost and validated power instrumentation for phones, microcontrollers, and edge boards, with clear rules for idle, radio, and cloud-side energy, is needed to make energy claims credible~\cite{henderson2020energy,luccioni2024power}. We also believe that the current benchmarks do not directly evaluate collaboration between small and large models or behavior under poor connectivity. Future benchmarks should define tasks with a known SLM-LLM gap, expose the router's decisions, and report APGR, escalation precision and recall, and pass$^k$ together, extending routing benchmarks~\cite{hu2024routerbench,ong2025routellm} to multi-step agentic tasks~\cite{yao2024taubench,ma2024agentboard}. Few, if any, agent benchmarks test behavior under intermittent connectivity; suites with scheduled outages, handovers, and store-and-forward delivery~\cite{fall2003dtn,kodheli2021satcom} would show whether agents degrade gracefully, abstain, or fail silently. Tasks grounded in real sensor data, including partial or corrupted modalities, also remain scarce~\cite{xu2024penetrative}.

The security and privacy risks introduced by collaboration have received little dedicated evaluation. Escalation channels, shared caches, and tool outputs all create new attack surfaces, so injection benchmarks~\cite{debenedetti2024agentdojo,greshake2023indirect} should be extended to split and collaborative deployments, together with measurements of leakage and inference attacks on transmitted context~\cite{shokri2017membership}. Many reported results are not statistically robust and may be affected by benchmark contamination. Confidence intervals, pass$^k$, paired tests, and variance across seeds and hosted-model versions should be reported routinely~\cite{miller2024errorbars,pineau2021reproducibility}. Procedurally generated tasks and periodically refreshed environments limit memorization and keep evaluation in step with model updates~\cite{kiela2021dynabench,rawles2025androidworld,sainz2023contamination}.

Lastly, the evaluation should ultimately move beyond short-term accuracy toward sustained, human-centered outcomes. IoT agents should be judged by results such as energy saved in a building over a month, user trust, and the rate of human interventions, rather than by turn-level accuracy~\cite{kapoor2025agentsmatter}, which requires longitudinal field trials on testbeds such as FIT IoT-LAB~\cite{adjih2015fitiotlab}. Across all of these problems, open harnesses and simulation or digital-twin infrastructure are the most common enablers (Fig.~\ref{fig:agenda}(b)), so shared evaluation infrastructure is likely a better investment than more isolated benchmarks.

\section{Conclusion}
Small and large model collaboration can enable capable IoT agents, but its performance depends on more than model accuracy. This paper formalizes collaboration as a routed, multi-tier process and presents an end-to-end taxonomy of more than twenty metrics. Our review of nineteen benchmarks and frameworks reveals that task success and systems efficiency are rarely evaluated alongside network resilience, collaboration quality, privacy, and security. We also show how latency, offloading, reliability, and benchmark size can affect evaluation outcomes. Finally, we outline a reference harness and research agenda for standardized, trace-driven, and trustworthy evaluation in real-world IoT environments.


\bibliographystyle{IEEEtran}
\bibliography{references}


 




\vfill

\end{document}